\documentclass[conference]{IEEEtran}
\IEEEoverridecommandlockouts

\usepackage{cite}
\usepackage{amsmath,amssymb,amsfonts}
\usepackage{graphicx}
\usepackage{textcomp}
\usepackage{xcolor}
\usepackage{tikz} 
\usepackage[nolist]{acronym}
\usepackage{hyperref}

\usepackage[linesnumbered,ruled,vlined]{algorithm2e}

\def\BibTeX{{\rm B\kern-.05em{\sc i\kern-.025em b}\kern-.08em
    T\kern-.1667em\lower.7ex\hbox{E}\kern-.125emX}}
\begin{document}

\newcommand\copyrighttext{%
    \small \begin{center} \color{red} \textcopyright\,2027 IEEE. This is the author's version of an article accepted for publication in ``105th IEEE Vehicular Technology Conference (VTC2027-Spring)". Personal use of this material is permitted. Permission from IEEE must be obtained for all other uses, in any current or future media, including reprinting/republishing this material for advertising or promotional purposes, creating new collective works, for resale or redistribution to servers or lists, or reuse of any copyrighted component of this work in other works.\end{center}}
\newcommand\copyrightnotice{%
	\begin{tikzpicture}[remember picture,overlay]
	\node[anchor=south,yshift=25.6cm] at (current page.south) 
	{\color{red}\parbox{\dimexpr\textwidth-\fboxsep-\fboxrule\relax}{\copyrighttext}};
	\end{tikzpicture}%
}

\title{\copyrightnotice \LARGE \bf  Local Conflict-Based Trajectory Repair for Coordinating Fleets of Car-Like Unmanned Ground Vehicles}

\author{Batbaina Guikoura$^1$, Daniel Bonilla Licea$^1$, and Giuseppe Silano$^2$ 
    \thanks{$^1$Batbaina Guikoura and Daniel Bonilla Licea are with the College of Computing, Mohammed VI Polytechnic University, 11103 Morocco (emails: {\tt\footnotesize \{batbaina.guikoura, daniel.bonilla\}@um6p.ma}).}
    \thanks{$^2$Giuseppe Silano is with the Department of Cybernetics, Faculty of Electrical Engineering, Czech Technical University in Prague, 12000 Prague, Czech Republic (e-mail: {\tt\small giuseppe.silano@fel.cvut.cz}).} 
    \thanks{This work was partially supported by Czech Science Foundation (GAČR) under project~27-00437M.}
}

\maketitle


\begin{acronym}
    \acro{BCT}[BCT]{Body Conflict Tree}
    \acro{CBS}[CBS]{Conflict-Based Search}
    \acro{CL-CBS}[CL-CBS]{Conflict-Based Search for Car-Like robots}
    \acro{LCBR}[LCBR]{Local Conflict-Based Trajectory Repair}
    \acro{MAPF}[MAPF]{Multi-Agent Path Finding}
    \acro{POI}[POI]{Point of Interest}
    \acro{POIs}[POIs]{Points of Interest}
    \acro{SLURM}[SLURM]{Simple Linux Utility for Resource Management}
    \acro{UGV}[UGV]{Unmanned Ground Vehicle}
    \acro{V2I}[V2I]{Vehicle-to-Infrastructure}
    \acro{SPADES}[SPADES]{Simultaneous Path Planning and Task Allocation in Dynamic
EnvironmentS}
\end{acronym}



\begin{abstract}
Coordinating fleets of car-like unmanned ground vehicles requires assigning vehicles to goals and computing collision-free, kinematically feasible trajectories. \ac{CL-CBS} resolves inter-vehicle collisions by replanning a constrained vehicle's entire trajectory each time a new conflict constraint is introduced, an effort that grows with the planning horizon even when the underlying conflict is temporally localized. This paper presents a sequential coordination framework combining trajectory-aware task assignment with \ac{LCBR}, a low-level mechanism that replans only a bounded temporal window around each detected conflict, preserves the unaffected trajectory prefix and suffix, and falls back to full-horizon replanning when local repair is infeasible. On 500 feasible instances across three map scales and fleets of up to 30 vehicles, same-conflict comparisons show that \ac{LCBR} reduces median search expansions by 75\% and low-level query runtime by 76\% on the largest maps, with only a 0.3\% median path-length increase and solver reliability comparable to \ac{CL-CBS}. A solver-level analysis further shows that these per-query gains attenuate substantially once aggregated over complete problem instances (median runtime reduction of 0.46\%), primarily because most instances terminate without triggering any conflict resolution, thereby clarifying when localized repair yields the greatest benefit.
\end{abstract}






\section{Introduction}
\label{sec:introduction}

Fleets of car-like \acp{UGV} are increasingly deployed in agriculture, logistics, and industrial sites, where a central coordinator, connected to the vehicles through \acl{V2I} links, must assign them to \ac{POIs} and dispatch collision-free trajectories~\cite{chen2021integrated,david2025simultaneous, bai2026coordinated}. Unlike the holonomic agents commonly assumed in classical \ac{MAPF}~\cite{stern2019multi}, Ackermann-steered vehicles have non-negligible footprints and nonholonomic steering constraints that must be explicitly considered during planning~\cite{wen2022cl,guo2024decentralized,bai2025multi}. Coordination becomes harder still when collision avoidance must be reconciled with these kinematic constraints in confined operating spaces~\cite{mangette2020confined,ahmad2022pacnav}, a challenge also encountered in \ac{MAPF}-inspired cooperative autonomous driving under a kinematic bicycle model~\cite{yan2024multi}.

\acf{CBS}~\cite{sharon2015conflict} addresses multi-agent coordination through a two-level architecture: a high-level search resolves inter-agent conflicts by introducing constraints, and a low-level planner replans the constrained agent. For car-like robots, \acf{CL-CBS}~\cite{wen2022cl} extends this paradigm with a \ac{BCT} and a spatiotemporal Hybrid-State A$^\star$ (SHA$^\star$) low-level planner. Each new conflict constraint triggers a SHA$^\star$ query over the constrained agent's full trajectory, whose cost grows with the trajectory length, even when the conflict affects only a temporally localized portion of it.

This observation motivates the central question of this work: \emph{can a temporally localized conflict be resolved by repairing only the affected trajectory segment while preserving the portions that remain valid?} To address it, we introduce \acf{LCBR}, which operates within the \ac{CL-CBS} constraint-tree process. When a conflict is selected, \ac{LCBR} first attempts to replan a bounded temporal segment of the constrained agent's trajectory while preserving the unaffected prefix and suffix. Full-horizon replanning is retained as a fallback whenever local repair is infeasible or inapplicable.

The main contributions of this work are:

\begin{itemize}
    \item \ac{LCBR}, a conflict-triggered mechanism that repairs a bounded trajectory segment within \ac{CL-CBS}, leaving its high-level search, conflict model, and low-level planner unchanged, and ensuring by construction that every reconstructed trajectory satisfies all accumulated branch constraints.
    \item Its integration into a sequential car-like \ac{UGV} coordination pipeline that combines trajectory-aware robot--\acs{POI} assignment with collision-free, kinematically feasible planning.
    \item A paired evaluation against full-horizon \ac{CL-CBS} across multiple map and fleet sizes, showing large per-query savings on long planning horizons and identifying why these savings attenuate at the solver level.
\end{itemize}

The remainder of the paper reviews related work in Section~\ref{sec:related}, formulates the problem in Section~\ref{sec:formulation}, presents the methodology in Section~\ref{sec:methodology}, evaluates it in Section~\ref{sec:experiments}, and concludes in Section~\ref{sec:conclusion}.



\section{Related Work}
\label{sec:related}

Integrated task assignment and multi-robot planning have been addressed through both coupled and sequential formulations. Coordination costs can be incorporated directly into task assignment~\cite{chen2021integrated}, \ac{SPADES} and extended-\ac{SPADES} combine assignment with multi-robot trajectory planning~\cite{david2025simultaneous}, and \ac{CBS}-based formulations integrate task assignment, sequencing, and coordinated path planning~\cite{bai2026coordinated}. For car-like agents, ICL-\ac{CBS}~\cite{fang2024coordinated} combines task allocation and SHA$^\star$ with priority-based branching in the high-level search. Our framework follows a sequential assignment-then-planning scheme; its contribution lies in the conflict-resolution mechanism rather than in this coupling.

\ac{CBS} has also been extended to more realistic motion models. K-CBS~\cite{kottinger2022conflict} addresses continuous kinodynamic motion with sampling-based low-level planning, \cite{wen2022cl} introduces body-conflict reasoning and spatiotemporal SHA$^\star$ for Ackermann-steered agents, and HCBS~\cite{bai2025multi} handles heterogeneous teams of holonomic and car-like robots through robot-specific low-level planners. These methods, like ICL-\ac{CBS}~\cite{fang2024coordinated}, retain full-horizon low-level replanning whenever a new constraint is introduced. \ac{LCBR} keeps the \ac{CL-CBS} conflict representation, \ac{BCT}, and SHA$^\star$ planner, but bounds the temporal extent of this replanning query.

Independently of \ac{CBS}, locality has long been exploited to reduce multi-agent planning effort. Windowed Hierarchical Cooperative A$^\star$~\cite{silver2005cooperative} bounds each agent's cooperative search to a fixed look-ahead window, trading completeness for scalability, but neither operates on a constraint tree nor repairs an existing trajectory. In \ac{MAPF} more broadly, \ac{MAPF}-LNS and MAPF-LNS2~\cite{li2021anytime,li2022mapf} use large neighborhood search to iteratively destroy and repair the paths of a \emph{subset of agents}, improving solution cost or resolving collisions, respectively; locality is thus applied across agents rather than along one agent's trajectory. X$^\star$/WAMPF~\cite{vedder2021x} repairs collisions within bounded local subspace windows while reusing prior search information, and K-ARC~\cite{qin2025k} constructs kinodynamic multi-robot solutions incrementally, segment by segment, concentrating coordination effort where conflicts occur. 
To the best of our knowledge, however, no prior method performs conflict-triggered, temporally bounded repair of a single car-like agent's existing trajectory within the constraint tree of a \ac{CBS}-family planner, which is the gap \ac{LCBR} addresses.



\section{Preliminaries}
\label{sec:formulation}

This section formalizes the car-like \ac{UGV} coordination problem addressed in this work. Section~\ref{subsec:robot_model} introduces the kinematic model and discretization shared by all robots, and Section~\ref{subsec:overall_problem} states the joint assignment-and-planning problem whose sequential solution is described in Section~\ref{sec:methodology}.



\subsection{UGV system model}
\label{subsec:robot_model}

We consider Ackermann-steered \acp{UGV} modeled as car-like robots, following the representation adopted in \ac{CL-CBS}~\cite{wen2022cl}. Robot $R_i$ has configuration 
\begin{equation}\label{eq:state}
    \mathbf{x}_i(t)=[x_i(t),\,y_i(t),\,\vartheta_i(t)]^\top \in \mathcal{C}, \qquad \mathcal{C}=\mathbb{R}^2\times\mathbb{S}^1,
\end{equation} 
where $(x_i,y_i)$ denotes its position, $\vartheta_i$ its heading, and $\mathbb{S}^1$ the unit circle of headings. The trajectory of $R_i$ is the map $\Gamma_i\colon [0,\infty)\to\mathcal{C}$, $\Gamma_i(t)=\mathbf{x}_i(t)$, with initial configuration
$\Gamma_i(0)=\mathbf{x}_i^0$.

Following~\cite{wen2022cl}, each robot is represented by an oriented rectangular footprint $S_i(\mathbf{x})\subset\mathbb{R}^2$, defined relative to its rear-axle reference point. The control input is $\mathbf{u}_i(t)=[v_i(t),\varphi_i(t)]^\top \in \mathbb{R}^2$, where $v_i$ is the longitudinal velocity and $\varphi_i$ the steering angle, subject to the steering-angle bound $|\varphi_i(t)|\leq\bar{\varphi}_i$ and the velocity bounds $\bar{v}_i^b\leq v_i(t)\leq \bar{v}_i^f$, where $\bar{\varphi}_i$ is the maximum steering angle, and $\bar{v}_i^b<0$ and $\bar{v}_i^f>0$ denote the backward and forward speed limits, respectively.
The corresponding kinematic bicycle model is
\begin{equation}
    \dot{x}_i=v_i\cos\vartheta_i,\quad
    \dot{y}_i=v_i\sin\vartheta_i,\quad
    \dot{\vartheta}_i=\frac{v_i}{l_i}\tan\varphi_i,
    \label{eq:kinematics}
\end{equation}
compactly written as $\dot{\mathbf x}_i=f(\mathbf x_i,\mathbf u_i)$, where $l_i$ is the wheelbase; the steering bound equivalently imposes a minimum turning radius $r_{\min}=l_i/\tan\bar\varphi_i$. Note that~\eqref{eq:kinematics} imposes no bound on longitudinal or angular acceleration: consecutive samples may therefore realize instantaneous changes in speed, heading rate, or direction of travel, 
a modeling choice inherited from~\cite{wen2022cl}.

As in \ac{CL-CBS}~\cite{wen2022cl}, trajectories are discretized with sampling period $T_s$, assuming constant controls over each interval
$[kT_s,(k+1)T_s]$. Planning, collision checking, and the conflict-resolution operations introduced in Section~\ref{sec:methodology} are therefore defined on the common temporal grid $t=kT_s$, $k\in\mathbb{N}$, on which all conflict times, trajectory durations, and repair-window boundaries lie. Accordingly, collision-freedom, formalized in \eqref{eq:c4}--\eqref{eq:c5} below,
is enforced only at sampling instants, and inter-sample penetration
is not formally excluded.



\subsection{Problem definition}
\label{subsec:overall_problem}

Consider $M$ Ackermann-steered robots $\mathcal{R}=\{R_i\}_{i=1}^M$, operating in a bounded workspace $\Omega\subset\mathbb{R}^2$ with static obstacles $\mathcal O\subset\Omega$, and $Q$ \acs{POIs} $\mathcal{P}=\{P_j\}_{j=1}^Q$. We consider the one-to-one case $M=Q$, where each robot starts from $\mathbf{x}_i^0\in\mathcal C$ and each \acs{POI} $P_j\in\mathcal C$ defines an obstacle-free goal configuration. Distinct goal footprints are assumed non-overlapping.

A coordination solution is $\mathcal S=(A,\Gamma,\mathbf u,T)$, where $A=[a_{ij}]\in\{0,1\}^{M\times Q}$ is the assignment matrix and $\Gamma=\{\Gamma_i\}_{i=1}^{M}$, $\mathbf u=\{\mathbf u_i\}_{i=1}^{M}$, $T=\{T_i\}_{i=1}^{M}$ collect the resulting trajectories, controls, and arrival times of the $M$ robots. For every candidate pair $(R_i,P_j)$, $i\in\{1,\ldots,M\}$, $j\in\{1,\ldots,Q\}$, we denote by $\gamma_{ij}$ a feasible trajectory connecting $\mathbf x_i^0$ to $P_j$ under~\eqref{eq:kinematics},  with duration $T_{ij}$ and velocity profile $v_{ij}(t)$. Its physical length is
\begin{equation}
   L(\gamma_{ij})=\int_0^{T_{ij}} |v_{ij}(t)|\,dt. 
\end{equation}   
whose discrete counterpart is evaluated by SHA$^\star$ through the motion primitives. For each $i$, let $j^\star$ be the index with $a_{ij^\star}=1$; the selected trajectory is $\Gamma_i=\gamma_{ij^\star}$, and the Sum of Costs (SoC) is $\operatorname{SoC}(\Gamma)=\sum_{i=1}^{M} L(\Gamma_i)$.

Following the path-length objective of CL-\ac{MAPF}~\cite{wen2022cl}, the joint coordination problem is
\begin{equation}
	\min_{A,\Gamma,\mathbf u,T}\operatorname{SoC}(\Gamma)
	\label{eq:overall_problem}
\end{equation}
subject to
\begin{align}
	&\sum_{j=1}^{Q} a_{ij}=1,\qquad
	\sum_{i=1}^{M} a_{ij}=1,\qquad
	a_{ij}\in\{0,1\},
	\tag{C1}\label{eq:c1}\\[2pt]
	&\Gamma_i(0)=\mathbf{x}_i^0,\qquad
	a_{ij}=1\Rightarrow\Gamma_i(T_i)=P_j,
	\notag\\[-2pt]
	&\Gamma_i(t)=\Gamma_i(T_i),\qquad t\geq T_i,
	\tag{C2}\label{eq:c2}\\[2pt]
	&\dot{\mathbf{x}}_i(t)
	=f\!\left(\mathbf{x}_i(t),\mathbf{u}_i(t)\right),
	\notag\\[-2pt]
	&|\varphi_i(t)|\leq\bar{\varphi}_i,\qquad
	\bar{v}_i^b\leq v_i(t)\leq\bar{v}_i^f,
	\tag{C3}\label{eq:c3}\\[2pt]
	&S_i\!\left(\Gamma_i(kT_s)\right)\subseteq\Omega,
	\notag\\[-2pt]
	&S_i\!\left(\Gamma_i(kT_s)\right)\cap\mathcal O=\varnothing,
	\tag{C4}\label{eq:c4}\\[2pt]
	&S_i\!\left(\Gamma_i(kT_s)\right)
	\cap S_n\!\left(\Gamma_n(kT_s)\right)=\varnothing,\quad
	n\neq i,\tag{C5}\label{eq:c5}.
	\notag
\end{align}
where all constraints hold for every $i,n\in\{1,\ldots,M\}$, $j\in\{1,\ldots,Q\}$, $t\geq0$, and $k\in\mathbb N$.

Constraints \eqref{eq:c1}--\eqref{eq:c5} enforce assignment, goal satisfaction, Ackermann feasibility, obstacle avoidance, and inter-robot collision avoidance, respectively. Problem~\eqref{eq:overall_problem}--\eqref{eq:c5} is a mixed discrete--continuous coordination problem, NP-hard in general; it is not solved to global optimality here. Section~\ref{sec:methodology} instead addresses it through a sequential decomposition that yields a feasible, generally suboptimal solution.



\section{Methodology}
\label{sec:methodology}

We address the reference problem sequentially through three stages: (1)~nominal trajectory generation, in which SHA$^\star$~\cite{wen2022cl} computes a candidate trajectory for every robot--\acs{POI} pair; (2)~task assignment, in which the Hungarian algorithm selects a collision-agnostic one-to-one assignment; and (3)~conflict resolution, in which \ac{LCBR} modifies the assigned trajectories to enforce inter-robot collision avoidance. Stages~1--2 are described in Section~\ref{subsec:task_assignment} and Stage~3 in Section~\ref{subsec:stage3}.



\subsection{Trajectory-aware task assignment}
\label{subsec:task_assignment}

For each robot--\acs{POI} pair $(R_i,P_j)$, 
SHA$^\star$ computes a
nominal trajectory $\gamma_{ij}$ accounting for Ackermann kinematics,
robot footprint, and static obstacles (Stage~1). Its assignment cost is
$L_{ij}$$=$$L(\gamma_{ij})$ if feasible and $L_{ij}=+\infty$ otherwise. Note that $L_{ij}$ depends only on the candidate trajectory of $R_i$ in isolation; inter-robot interactions are resolved separately in Stage~3. Computing $L_{ij}$ for every pair requires $MQ$ calls to SHA$^\star$.

The one-to-one assignment (Stage~2) is obtained by applying the Hungarian algorithm~\cite{kuhn1955hungarian} to the cost matrix $L=[L_{ij}]$:
\begin{equation}
	A^\star=\arg\min_A
	\sum_{i=1}^{M}\sum_{j=1}^{Q}a_{ij}L_{ij},
	\qquad A\ \text{satisfies}~\eqref{eq:c1}.
	\label{eq:lap}
\end{equation}

If no finite-cost perfect matching exists, the instance is infeasible.
For each  $i$, let $j^\star$ denote the index satisfying $a_{ij}^\star=1$, unique by~\eqref{eq:c1}; we set
$\Gamma_i^R=\gamma_{ij^\star}$, yielding
$\Gamma^R=\{\Gamma_1^R,\ldots,\Gamma_M^R\}$.
Inter-robot conflicts within $\Gamma^R$ are resolved by \ac{LCBR}.



\subsection{Local conflict-based trajectory repair}
\label{subsec:stage3}

Given $\Gamma^R$, \ac{LCBR} retains the \ac{BCT}, body-conflict branching, and SHA$^\star$ planner of \ac{CL-CBS}~\cite{wen2022cl}, but restricts low-level replanning to a bounded segment around the detected conflict. The unaffected prefix and suffix are preserved, the suffix is temporally shifted when repair duration changes, and full-horizon SHA$^\star$ is retained as fallback. The repair margin $\delta_w$ is the only additional parameter.

At \ac{BCT} node $N$, $\Gamma^N=\{\Gamma_1^N,\ldots,\Gamma_M^N\}$ denotes the current trajectories and $\mathcal K_i^N$ the accumulated constraints of $R_i$. A child constraint $c_{\mathrm{new}}$ yields
$\mathcal K_i^{N'}=\mathcal K_i^N\cup\{c_{\mathrm{new}}\}$. We write
$\Gamma_i\models\mathcal K_i$ when trajectory $\Gamma_i$ satisfies every spatiotemporal constraint in $\mathcal K_i$.
As in \ac{CL-CBS}, \ac{BCT} nodes are expanded by increasing
$\operatorname{Cost}(N)=\sum_i g(\Gamma_i^N)$, where $g(\Gamma_i^N)$ denotes the accumulated low-level planning cost of robot $R_i$ along trajectory $\Gamma_i^N$.

\subsubsection{Conflict detection}
\label{subsubsec:conflict_detection}
\ac{LCBR} retains the conflict detection and branching mechanism of
\ac{CL-CBS}~\cite{wen2022cl}. At \ac{BCT} node $N$, a body conflict between $R_i$ and $R_n$ at time $t$ is $K=\langle R_i,R_n,B_t^i,B_t^n,t\rangle$, with
$B_t^i=S_i(\Gamma_i^N(t))$, $B_t^n=S_n(\Gamma_n^N(t))$, and
$B_t^i\cap B_t^n\neq\varnothing$. It generates the branch constraints
$c_i=\langle R_i, B_t^n,I_K\rangle$ and
$c_n=\langle R_n,B_t^i,I_K\rangle$, where
$I_K=[t-\delta_T,t+\delta_T]\cap[0,\infty)$ and $\delta_T$ is the
temporal safety margin. Each constraint defines one \ac{BCT} child for the corresponding robot.

\subsubsection{Repair window extraction}
\label{subsubsec:repair_window}
For a conflict
$K=\langle R_i,R_n,B_t^i,B_t^n,t\rangle$, let $T_i^N$ denote the
duration of the constrained trajectory $\Gamma_i^N$. \ac{LCBR} defines a repair margin $\delta_w\in T_s\mathbb{N}$ and
\begin{align}
	t^-&=\max(0,t-\delta_w), &
	t^+&=\min(T_i^N,t+\delta_w), \notag\\
	W&=[t^-,t^+], &
	T_w&=t^+-t^-,
	\label{eq:window}
\end{align}
with boundary configurations $\mathbf{x}_s=\Gamma_i^N(t^-)$ and $\mathbf{x}_g=\Gamma_i^N(t^+)$. To contain the branch-constraint interval $I_K$ with at least one sampling step on each side, we require
$\delta_w\geq\delta_T+T_s$. Clipped windows are allowed, and the reconstructed trajectory is subsequently validated against $\mathcal K_i^{N'}$.

\subsubsection{Local replanning}
\label{subsubsec:local_replanning}
\ac{LCBR} invokes the same SHA$^\star$ planner as in~\cite{wen2022cl}, but only between the repair-window boundaries, starting the query at the window's absolute time $t^-$ so that  $\mathcal K_i^{N'}$is checked at the correct instants 
\begin{equation}
	(\tilde\Gamma_i,\tilde T)=\operatorname{SHA^\star}(\mathbf{x}_s,t^-,\mathbf{x}_g,\mathcal K_i^{N'}).
	\label{eq:local_problem}
\end{equation}

The planner, motion primitives, and search cost remain unchanged; only the query horizon and its temporal offset are restricted. The segment $\tilde\Gamma_i$ is defined on $[t^-,t^-+\tilde T]$ and reconnects $\mathbf{x}_s$ to $\mathbf{x}_g$, with  $\tilde T\in T_s\mathbb N$ determined by the search and possibly different from $T_w$, yielding $\Delta T=\tilde T-T_w$.

\subsubsection{Trajectory integration and fallback}
\label{subsubsec:trajectory_integration}
The repaired segment replaces the original window while the prefix and
suffix are preserved:
\begin{equation}
	\Gamma_i^{N'}(t)=
	\begin{cases}
		\Gamma_i^N(t), & t<t^-,\\
		\tilde\Gamma_i(t), & t^-\leq t\leq t^-+\tilde T,\\
		\Gamma_i^N(t-\Delta T), & t>t^-+\tilde T.
	\end{cases}
	\label{eq:concat}
\end{equation}

The suffix is thus shifted by $\Delta T$, yielding $T_i^{N'}=T_i^N+\Delta T$. Since $\Delta T\in T_s\mathbb{Z}$, the reconstructed trajectory remains on the temporal grid. Its cost $g(\Gamma_i^{N'})$ is recomputed over the complete reconstructed trajectory, which is then validated against $\mathcal K_i^{N'}$; subsequent inter-robot conflicts are handled normally by the \ac{BCT}.

If local repair is infeasible, invalid after reconstruction, or inapplicable because $t\geq T_i^N$, \ac{LCBR} falls back to the original full-horizon \ac{CL-CBS} query from $\mathbf{x}_i^0$ to the assigned goal under $\mathcal K_i^{N'}$.

\begin{algorithm}[t]
	\caption{Local Trajectory Repair}
	\label{alg:localrepair}
	\small
	\KwIn{$\Gamma_i^N$, conflict $K$ at time $t$, repair margin
		$\delta_w$, constraints $\mathcal K_i^{N'}$}
	\KwOut{Repaired trajectory or \textsc{Failure}}
	
	\lIf{$t\geq T_i^N$}{\Return{\textsc{Failure}}}
	
	Compute $W=[t^-,t^+]$ and $T_w$ using~\eqref{eq:window}\;
	
	$\mathbf{x}_s\leftarrow\Gamma_i^N(t^-)$;\quad
	$\mathbf{x}_g\leftarrow\Gamma_i^N(t^+)$\;
	
	$(\tilde\Gamma_i,\tilde T)\leftarrow
	\operatorname{SHA^\star}
	(\mathbf{x}_s,t^-,\mathbf{x}_g,\mathcal K_i^{N'})$\;
	
	\lIf{$\tilde\Gamma_i=\varnothing$}{\Return{\textsc{Failure}}}
	
	$\Delta T\leftarrow \tilde T-T_w$;\quad
	$\Gamma_i^{trial}\leftarrow$ \eqref{eq:concat}\;
	
	\lIf{$\Gamma_i^{trial}\not\models\mathcal K_i^{N'}$}
	{\Return{\textsc{Failure}}}
	
	\Return{$\Gamma_i^{trial}$}
\end{algorithm}

\begin{algorithm}[t]
	\caption{LCBR within CL-CBS}
	\label{alg:ltr}
	\small
	\KwIn{Nominal trajectories $\Gamma^R$, repair margin $\delta_w$}
	\KwOut{Collision-free trajectories $\Gamma^\star$ or \textsc{Failure}}
	Initialize BCT with $\Gamma^R$\;
	\While{BCT is not empty}{
		Pop minimum-cost node $N$\;	
		$K^\star\leftarrow\textsc{CollisionDetect}(\Gamma^N)$\;
		\lIf{$K^\star=\varnothing$}{\Return{$\Gamma^\star\leftarrow\Gamma^N$}}
		Generate the two branch constraints from $K^\star$\;		
		\ForEach{constraint $c_{\rm new}$ on robot $R_i$}{
			$N'\leftarrow\textsc{Copy}(N)$;\quad
			$\mathcal K_i^{N'}\leftarrow
			\mathcal K_i^N\cup\{c_{\rm new}\}$\;
			$\Gamma_i^{N'}\leftarrow
			\textsc{LocalRepair}
			(\Gamma_i^N,K^\star,\delta_w,\mathcal K_i^{N'})$\;
			\If{$\Gamma_i^{N'}=\textsc{Failure}$}{
				$\Gamma_i^{N'}\leftarrow
				\operatorname{SHA^\star}
				(\mathbf{x}_i^0,0,\operatorname{goal}(R_i),
				\mathcal K_i^{N'})$\;
			}
			\If{$\Gamma_i^{N'}\neq\varnothing$}{
				$\mathrm{Cost}(N')\leftarrow\sum_{k} g(\Gamma_k^{N'})$;\quad
				insert $N'$ into BCT\;
			}
		}
	}
	\Return{\textsc{Failure}}
\end{algorithm}

\begin{figure*}[tb]
	\centering
	\includegraphics[ height=0.18\textheight,
    keepaspectratio]{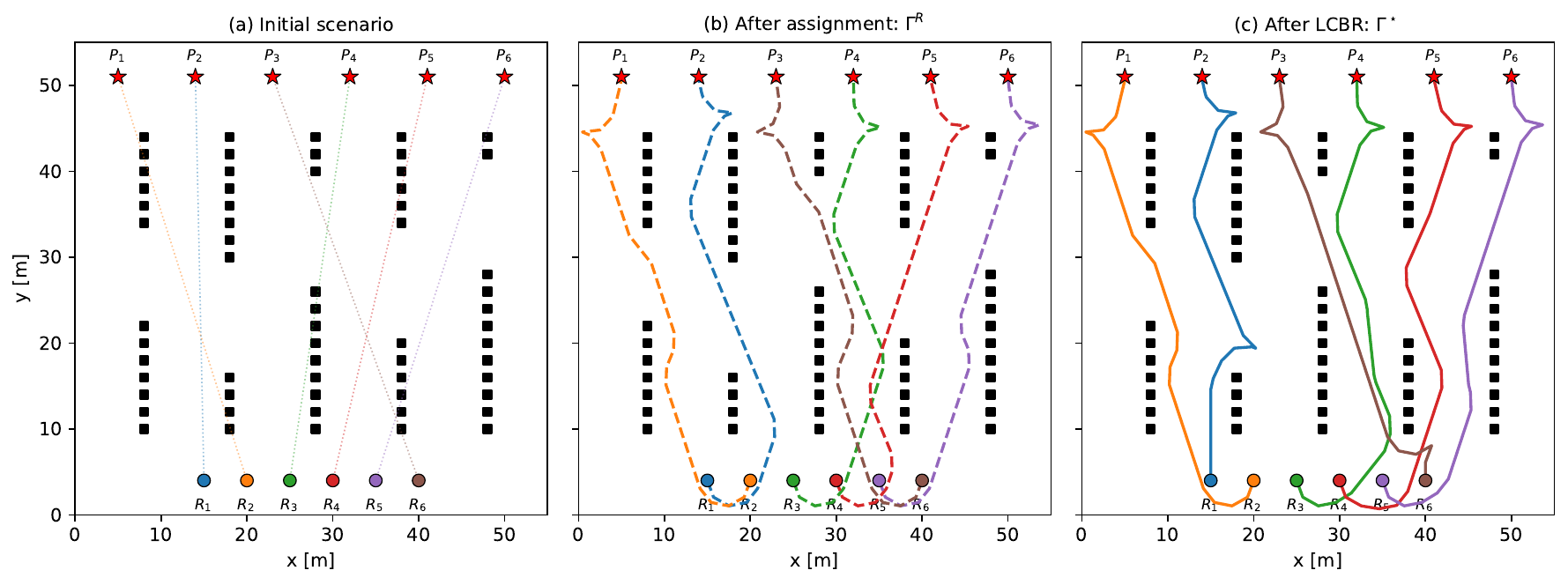}
    \vspace{-1.3em}
	\caption{End-to-end coordination of six \acp{UGV}: (a) robot--\ac{POI} assignment, (b) nominal trajectories $\Gamma^R$, and (c) collision-free trajectories $\Gamma^\star$ after \ac{LCBR}.}
\label{fig:qualitative}
    \vspace*{-0.75em}
\end{figure*}

\begin{figure*}[tb]
	\centering
	
	\begin{minipage}[t]{0.30\textwidth}
		\centering
		\includegraphics[width=0.90\linewidth]{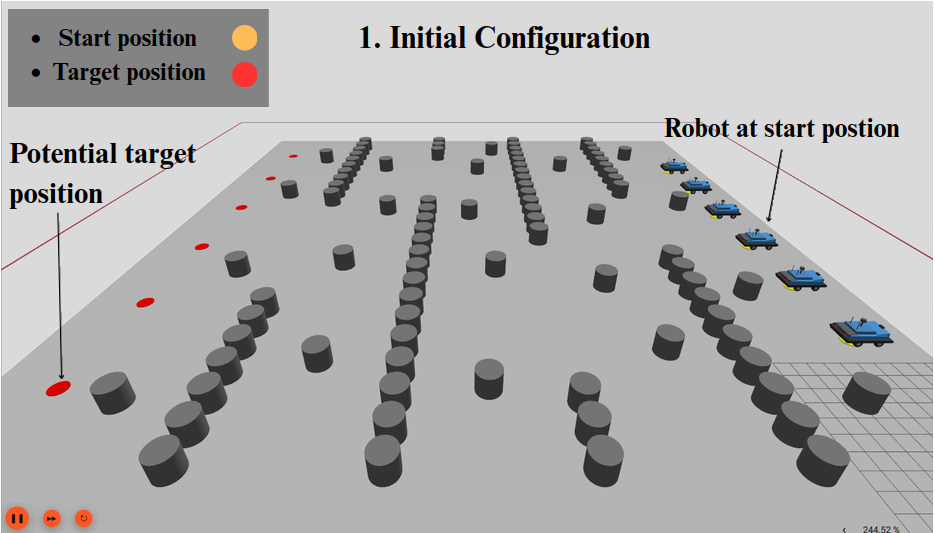}
		\label{fig:gazebo_initial}
	\end{minipage}%
	\begin{minipage}[t]{0.30\textwidth}
		\centering
		\includegraphics[width=0.90\linewidth]{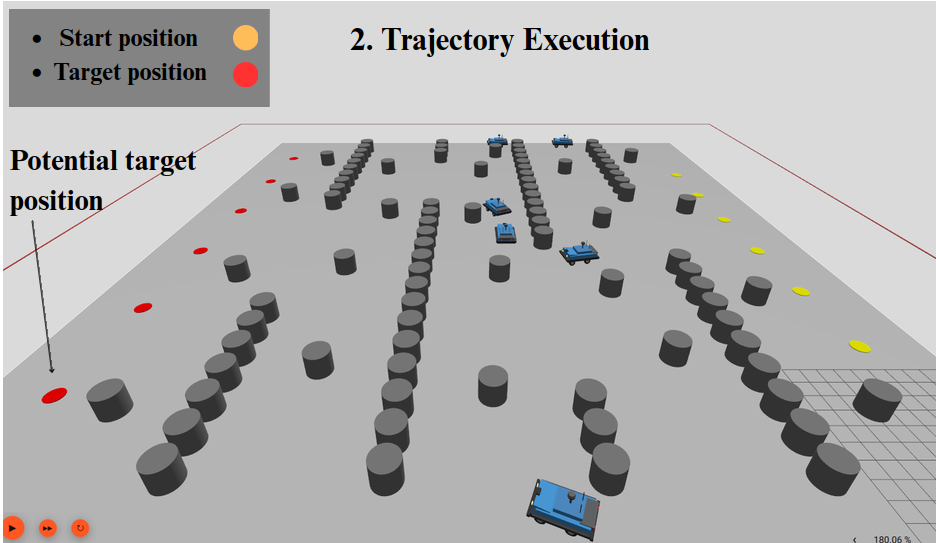}
		\label{fig:gazebo_execution}
	\end{minipage}%
	\begin{minipage}[t]{0.30\textwidth}
		\centering
		\includegraphics[width=0.90\linewidth]{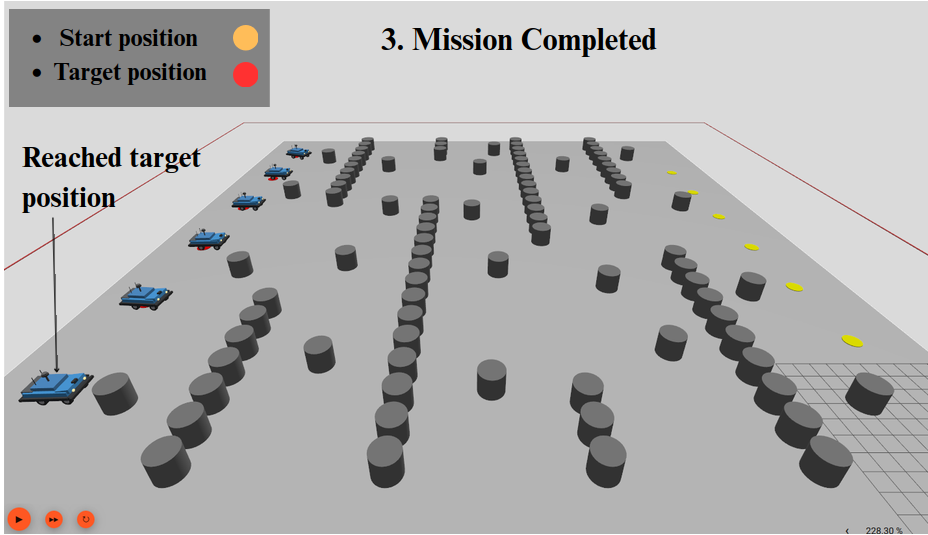}
		\label{fig:gazebo_final}
	\end{minipage}
	\vspace*{-1.0em}
	\caption{Gazebo simulation: (a) initial configuration of six \acp{UGV} and targets, (b) trajectory execution toward the assigned targets, and (c) final configuration.}
\label{fig:gazebo_simulation}
    \vspace*{-1.5em}
\end{figure*}



\section{Experimental Evaluation}
\label{sec:experiments}

The C++ implementation uses Boost and OMPL with Reeds--Shepp paths in SHA$^\star$; each solver execution is single-threaded, and the analysis was performed in Python. We use the same vehicle configuration as in~\cite{wen2022cl}: robots have a $2\times3$\,m rectangular footprint, a minimum turning radius $r_{\min}=3$\,m, and velocity bounds $\bar{v}_i^b=-2$\,m/s and $\bar{v}_i^f=2$\,m/s. SHA$^\star$ uses six forward/backward motion primitives and a wait action, with angular discretization $\Delta\vartheta=0.706$\, rad.
Time is discretized using a sampling interval of $T_s=1$ planning step, and the temporal safety margin $\delta_T=2T_s$. The Stage-3 solver timeout is $180$\,s per instance. Unless otherwise noted, \ac{LCBR} uses a default repair margin $\delta_w=10T_s$, fixed before the repair-window sensitivity study reported below.

We selected 550 instances from the public \ac{CL-CBS} dataset\footnote{\url{https://github.com/APRIL-ZJU/CL-CBS}}: $50{\times}50$ with $M\in\{5,10,15,20\}$, $100{\times}100$ with $M\in\{5,10,20,30\}$, and $300{\times}300$ with $M\in\{10,20,30\}$. Instances without a feasible assignment are excluded from conflict resolution, leaving 500 instances that reach Stage~3. The $50{\times}50$ campaign ran on Ubuntu~24.04 (Intel i7-7600U, 2.80\,GHz, 8\,GB RAM), whereas the larger campaigns ran on the Toubkal HPC platform under Rocky Linux~8.10 (Intel Xeon Platinum 8276, 2.20\,GHz), as \ac{SLURM} jobs with 8 CPUs and 16\,GB of memory each. Absolute runtimes are therefore not compared across hardware environments; all runtime comparisons are ratios between paired runs executed in the same environment.

\ac{CL-CBS} and \ac{LCBR} use identical assignments, nominal trajectories, motion and collision models, SHA$^\star$, and \ac{BCT} settings, differing only in low-level replanning. For each \emph{eligible} local repair, i.e., a repair attempt satisfying $t<T_i^N$ (Line~1 of Algorithm~\ref{alg:localrepair}), a paired probe additionally runs full-horizon SHA$^\star$ for the same robot, \ac{BCT} child, and constraints $\mathcal K_i^{N'}$; this counterfactual query does not alter the \ac{BCT}, and its runtime is excluded from the reported solver times. A \emph{usable paired query} is one in which both the local and the full-horizon SHA$^\star$ queries succeed within the timeout, and a \emph{paired-active instance} is one containing at least one usable paired query. The implementation is publicly available\footnote{\url{https://github.com/Batbaina/LCBR-UGV-Coordination}}.



\subsection{Results}
\label{subsec:results}

\paragraph{Qualitative illustration}
Figure~\ref{fig:qualitative} illustrates the complete coordination pipeline on a fleet of six UGVs in a customized agricultural scenario. Trajectory-aware assignment yields the nominal set $\Gamma^R$, which may contain inter-robot conflicts that \ac{LCBR} then resolves. We additionally executed the resulting trajectories in Gazebo and ROS~2 (Figure~\ref{fig:gazebo_simulation}) as a qualitative feasibility check, without a quantitative fidelity metric against the kinematic model.

\paragraph{Solver reliability and local repair}
Among the 500 instances that reached conflict resolution, \ac{CL-CBS} and \ac{LCBR} both solved 496; one was solved only by \ac{LCBR}, and three timed out with both methods. No instance was solved only by \ac{CL-CBS}. Among eligible local-repair attempts, \ac{LCBR} succeeded in 99.66\% of cases. Over all repair decisions, including
inapplicable cases, full-horizon fallback was invoked in 20.31\% of cases, decreasing to 6.25\% on the $300\times300$ maps.

\begin{figure}[tb]
	\centering
    \scalebox{0.5}{
    	\includegraphics{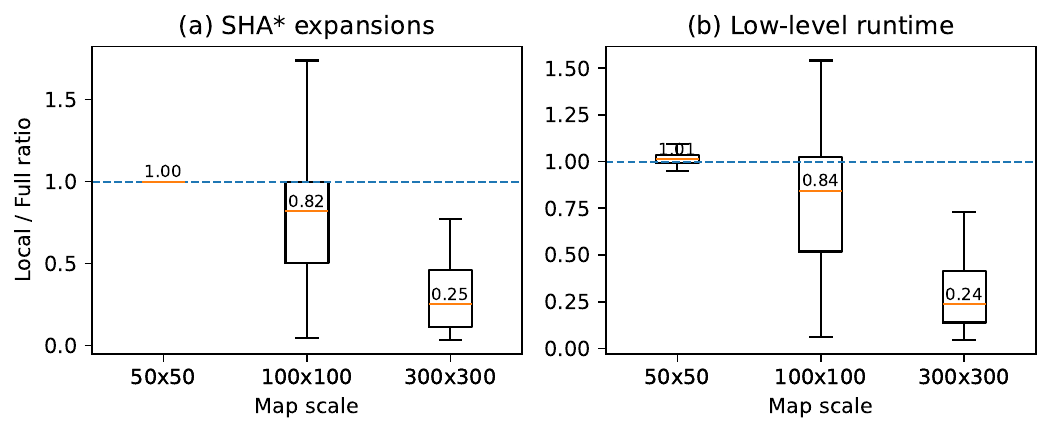}
    }
    \vspace{-2.15em}
	\caption{Same-conflict comparison of local and full-horizon SHA$^\star$ replanning at the instance level: (a) search expansions and (b) low-level query runtime. Each instance is represented by the median ratio over its paired queries. The dashed line at $1$ indicates equal performance; values below $1$ favor local	replanning.}
	\label{fig:local_vs_full}
    \vspace{-1.25em}
\end{figure}

\paragraph{Local vs. full-horizon replanning}
The same-conflict probe yielded 18,581 usable paired queries across 248 paired-active instances. The fraction of queries with a repair window strictly smaller than the current trajectory increased from 35.45\% on $50{\times}50$ maps to 62.91\% on $100{\times}100$ and 99.72\% on $300{\times}300$. At the instance level, median Local/Full SHA$^\star$ expansion ratios were 1.000, 0.820, and 0.252, while query-runtime ratios were 1.012, 0.843, and 0.236, respectively (Figure~\ref{fig:local_vs_full}). Hence, on $300{\times}300$ maps, \ac{LCBR} reduced expansions by 74.81\% and low-level query runtime by 76.42\%, with a median per query path-length increase only a 0.31\%. The expansion and runtime reductions were statistically significant on both $100{\times}100$ and $300{\times}300$ maps (Wilcoxon signed-rank test, $p<10^{-6}$). In contrast, across all 146 commonly solved $300{\times}300$ instances, the median paired Stage-3 runtime reduction was only 0.46\%: the large per-query gains do not
translate proportionally to solver-level runtime, as analyzed next.

\paragraph{Solver-level breakdown}
Of the 146 commonly solved $300{\times}300$ instances, 41 are conflict-active, whereas 105 terminate at the \ac{BCT} root without conflict-triggered replanning; on the conflict-active subset, both methods expand a median of two \ac{BCT} nodes, while the median number of low-level calls is two for \ac{CL-CBS} and three for \ac{LCBR}. SHA$^\star$ accounts for approximately 99\% of Stage~3 runtime for both methods, and \ac{LCBR} reduces the median paired cumulative low-level runtime by 3.47\% and the complete Stage~3 runtime by 3.27\%. The additional low-level call is primarily due to fallback: 30 of the 41 conflict-active instances trigger at least one full-horizon SHA$^\star$ fallback after an inapplicable local repair. Finally, on the hardest quartile of the 146 instances, selected by \ac{CL-CBS} Stage~3 runtime, \ac{LCBR} achieves a 2.90\% median paired runtime reduction and is faster on 32 of 37 instances.

\begin{figure}[tb]
	\centering
	\includegraphics[width=0.56\columnwidth,keepaspectratio]
	{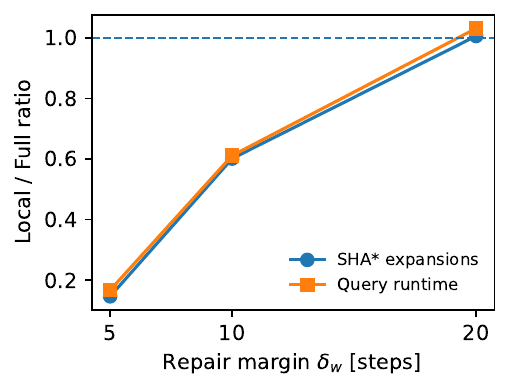}
    \vspace{-1.5em}
	\caption{Sensitivity to the repair margin $\delta_w$ (in sampling steps $T_s$) over 129 paired-active instances. Ratios compare local and full-horizon replanning; the dashed line at $1$ indicates equal performance.}
    \label{fig:delta_w}
    \vspace{-0.75em}
\end{figure}

\paragraph{Repair-window sensitivity}
We evaluated the repair margin for $\delta_w\in\{5,10,20\}\,T_s$ on a subset of 129 paired-active instances (88 from $100{\times}100$ maps and 41 from $300{\times}300$ maps), retaining timeouts as outcomes. Smaller windows substantially reduced low-level search effort: median Local/Full expansion ratios were 0.146, 0.601, and 1.006, corresponding to reductions of 85.37\% and 39.86\% for $\delta_w=5T_s$ and $10T_s$, respectively, and a 0.63\% increase for $\delta_w=20T_s$. Query runtime followed the same trend, with reductions of 83.32\% and 38.87\% and a 3.15\% increase, respectively. However, $\delta_w=5T_s$ incurred a 0.72\% median path-length increase and one timeout (128/129 successes), whereas $\delta_w=10T_s$ and $20T_s$ solved all 129 instances with no median path-length penalty. These results expose a locality--robustness trade-off: smaller windows yield greater low-level savings, whereas larger windows approach full-horizon replanning; $\delta_w=10T_s$ provides an intermediate operating point.



\subsection{Discussion}
\label{subsec:discussion}

The benefit of \ac{LCBR} grows with the ratio of trajectory length to repair-window size. On the $50{\times}50$ maps, windows often cover most of the trajectory, making local and full-horizon queries largely comparable; on the $300{\times}300$ maps, nearly all windows are strictly shorter than the trajectory and low-level search effort drops substantially. The $\delta_w$ study exposes the corresponding trade-off: smaller windows yield greater savings at a small cost in robustness and path length, while larger ones approach full-horizon replanning.

These per-query gains do not translate into equivalent solver-level speedups. On the 41 conflict-active $300{\times}300$ instances, the 76.42\% median reduction in low-level query runtime shrinks to median paired reductions of 3.47\% in cumulative low-level runtime and 3.27\% in Stage~3 runtime, of which SHA$^\star$ accounts for approximately 99\%. The attenuation stems from full-horizon fallback queries, which are only 71 of 1645 low-level calls (4.32\%) but consume 63.90\% of low-level runtime. They are mainly triggered by conflicts occurring after the constrained robot has reached its goal ($t\geq T_i^N$), where local repair is inapplicable. Across all 146 commonly solved instances, the reduction falls to 0.46\%, as 105 terminate at the \ac{BCT} root without conflict-triggered replanning. End-to-end runtime is instead dominated by Stage~1: on the $50{\times}50$, $100{\times}100$, and $300{\times}300$ maps, the median per-instance runtime shares for CL-CBS/LCBR over commonly solved instances are 96.86\%/96.56\%, 98.46\%/98.59\%, and 99.59\%/99.60\% for Stage~1, versus 1.38\%/1.33\%, 0.02\%/0.02\%, and 0.001\%/0.001\% for Stage~3. Even on conflict-active instances, median Stage-3 shares remain below 5.1\% for both methods on all map sizes.

\ac{LCBR} is therefore most useful when conflicts affect localized portions of comparatively long trajectories. Its fallback preserves reliability comparable to \ac{CL-CBS}, but bounds the solver-level benefit when local repair is inapplicable. Moreover, since local repair fixes the prefix and suffix, a repaired trajectory may not be cost-optimal under its constraints, so $\mathrm{Cost}(N)$ no longer equals the cost of the best constrained solution at node $N$; empirically, the penalty is small (0.31\% median path-length increase in paired replanning queries). In a centralized \ac{V2I} setting, modifying only a bounded portion of each dispatched trajectory could also reduce the size of updates sent to vehicles, an effect not evaluated here. Finally, the evaluation is simulation-based and assumes static, known environments and fixed one-to-one assignments during conflict resolution.



\section{Conclusion}
\label{sec:conclusion}

This paper introduced \ac{LCBR}, a conflict-resolution mechanism for car-like \ac{UGV} coordination, embedded in a sequential assignment-and-planning pipeline. Within \ac{CL-CBS}, it confines conflict-triggered replanning to a bounded temporal segment, preserving unaffected trajectory portions and retaining full-horizon SHA$^\star$ as fallback. In same-conflict experiments on $300{\times}300$ maps, it achieved median reductions of 74.81\% in SHA$^\star$ expansions and 76.42\% in low-level query runtime, with only a 0.31\% median path-length increase and reliability comparable to \ac{CL-CBS}. Solver-level gains were considerably smaller: the median Stage~3 runtime reduction was 3.27\% on the 41 conflict-active instances, where fallback queries consume much of the remaining low-level effort, and 0.46\% over all 146 commonly solved instances, most of which terminate at the \ac{BCT} root. Localized repair is thus most beneficial when windows are short relative to the replanned trajectories, with window size trading computational savings against robustness. Future work will extend local repair to post-goal conflicts, investigate adaptive window selection, and address dynamic environments and online task changes.


\section*{Acknowledgment}
The authors used ChatGPT (GPT-6 Astra) to proofread and refine the exposition. The authors independently verified all outputs generated by these tools and assume full responsibility for the content of the article.


\bibliographystyle{IEEEtran}
\bibliography{reference}

@inproceedings{stern2019multi,
  title={Multi-agent pathfinding: Definitions, variants, and benchmarks},
  author={Stern, Roni and others},
  booktitle={Proc. Int. Symp. Combinatorial Search},
  volume={10},
  number={1},
  pages={151--158},
  year={2019}
}

@article{bai2025multi,
  title={{Multi-agent Path Planning Based on Conflict-Based Search (CBS) Variations for Heterogeneous Robots}},
  author={Bai, Yifan and others},
  journal={J. Intell. Robot. Syst.},
  volume={111},
  number={1},
  pages={26},
  year={2025},
  publisher={Springer}
}

@article{david2025simultaneous,
  author  = {David, Jennifer and Valencia, Rafael},
  title   = {Simultaneous path planning and task allocation in dynamic environments},
  journal = {Robotics},
  volume  = {14},
  number  = {2},
  pages   = {17},
  year    = {2025}
}

@inproceedings{li2021anytime,
  author    = {Li, Jiaoyang and others},
  title     = {{Anytime Multi-Agent Path Finding via Large Neighborhood Search}},
  booktitle = {Proc. Int. Joint Conf. Artif. Intell.},
  year      = {2021},
  pages     = {4127--4135},
  doi       = {10.24963/IJCAI.2021/568}
}

@inproceedings{li2022mapf,
  author    = {Li, Jiaoyang and others},
  title     = {{{MAPF-LNS2}: Fast Repairing for Multi-Agent Path Finding via Large Neighborhood Search}},
  booktitle = {Proc. AAAI Conf. Artif. Intell.},
  year      = {2022},
  volume    = {36},
  number    = {9},
  pages     = {10256--10265},
  doi       = {10.1609/aaai.v36i9.21266}
}

@inproceedings{silver2005cooperative,
  author    = {Silver, David},
  title     = {Cooperative Pathfinding},
  booktitle = {Proc. Artif. Intell. Interactive Digit. Entertainment Conf.},
  year      = {2005},
  volume    = {1},
  number    = {1},
  pages     = {117--122},
  doi       = {10.1609/aiide.v1i1.18726}
}

@article{chen2021integrated,
	title={Integrated task assignment and path planning for capacitated multi-agent pickup and delivery},
	author={Chen, Zhe and others},
	journal={IEEE Robot. Autom. Lett.},
	volume={6},
	number={3},
	pages={5816--5823},
	year={2021},
	publisher={IEEE}
}

@article{qin2025k,
	title={{K-ARC: Adaptive Robot Coordination for Multi-Robot Kinodynamic Planning}},
	author={Qin, Mike and others},
	journal={IEEE Robot. Autom. Lett.},
	year={2025},
	publisher={IEEE},
    volume={10},
    number={10},
    pages={10562--10569},
}

@article{vedder2021x,
	title={{X*: Anytime Multi-Agent Path Finding for Sparse Domains using Window-Based Iterative Repairs}},
	author={Vedder, Kyle and Biswas, Joydeep},
	journal={Artif. Intell.},
	volume={291},
	pages={103417},
	year={2021},
	publisher={Elsevier}
}

@article{fang2024coordinated,
	title={A coordinated scheduling approach for task assignment and multi-agent path planning},
	author={Fang, Chengyuan and others},
	journal={J. King Saud Univ. Comput. Inf. Sci.},
	volume={36},
	number={1},
	pages={101930},
	year={2024},
	publisher={Elsevier}
}

@inproceedings{kottinger2022conflict,
	title={Conflict-based search for multi-robot motion planning with kinodynamic constraints},
	author={Kottinger, Justin and others},
	booktitle={Proc. IEEE/RSJ Int. Conf. Intell. Robots Syst.},
	pages={13494--13499},
	year={2022}
}

@article{wen2022cl,
	title={CL-MAPF: Multi-agent path finding for car-like robots with kinematic and spatiotemporal constraints},
	author={Wen, Licheng and others},
	journal={Robot. Auton. Syst.},
	volume={150},
	pages={103997},
	year={2022},
	publisher={Elsevier}
}

@article{sharon2015conflict,
  title={Conflict-based search for optimal multi-agent pathfinding},
  author={Sharon, Guni and others},
  journal={Artif. Intell.},
  volume={219},
  pages={40--66},
  year={2015},
  publisher={Elsevier}
}

@article{bai2026coordinated,
  title={Coordinated Task Assignment and Path Planning with Trajectory Optimization for Multi-agent Systems},
  author={Bai, Yifan and others},
  journal={Int. J. Control Autom. Syst.},
  pages={1--13},
  year={2026},
  publisher={Springer}
}

@INPROCEEDINGS{mangette2020confined,
  author={Mangette, Clayton and others},
  booktitle={Proc. IEEE/RSJ Int. Conf. Intell. Robots Syst.}, 
  title={Multi-Robot Coordinated Planning in Confined Environments under Kinematic Constraints}, 
  year={2020},
  volume={},
  number={},
  pages={7999-8004},
  doi={10.1109/IROS45743.2020.9341213}}

@inproceedings{yan2024multi,
  title={Multi-agent path finding for cooperative autonomous driving},
  author={Yan, Zhongxia and others},
  booktitle={Proc. IEEE Int. Conf. Robot. Autom.},
  pages={12361--12367},
  year={2024}
}

@inproceedings{guo2024decentralized,
  title={Decentralized lifelong path planning for multiple ackerman car-like robots},
  author={Guo, Teng and Yu, Jingjin},
  booktitle={Proc. IEEE Int. Conf. Robot. Autom.},
  pages={7041--7047},
  year={2024}
}

@article{ahmad2022pacnav,
  title={PACNav: a collective navigation approach for UAV swarms deprived of communication and external localization},
  author={Ahmad, Afzal and others},
  journal={Bioinspir. Biomim.},
  volume={17},
  number={6},
  pages={066019},
  year={2022},
  publisher={IOP Publishing}
}

@article{kuhn1955hungarian,
  title={The Hungarian method for the assignment problem},
  author={Kuhn, Harold W},
  journal={Nav. Res. Logist.},
  volume={2},
  number={1-2},
  pages={83--97},
  year={1955},
  publisher={Wiley Online Library}
}


\end{document}